\documentclass[10pt,a4paper]{article}
\usepackage{amsmath,amssymb}
\usepackage{qwen_report}
\usepackage{booktabs,array,tabularx,colortbl,placeins}
\makeatletter
\let\report@makecaption\@makecaption
\usepackage{caption}
\AtBeginDocument{\let\@makecaption\report@makecaption}
\makeatother
\usepackage{xcolor,tikz}
\usetikzlibrary{arrows.meta,backgrounds,positioning,calc}
\definecolor{reportlink}{HTML}{000080}
\usepackage[colorlinks=true,allcolors=reportlink]{hyperref}
\tikzset{turn flow/.style={draw=omniarrow,line width=.8pt,shorten >=1.5pt,shorten <=1.5pt,
    -{Latex[length=1.7mm,width=1.25mm]}}}
\tikzset{
    pics/scale display/.style={code={
        \draw[draw=omniborder,line width=.45pt,fill=white,rounded corners=1pt]
            (-.043\linewidth,8pt) rectangle (.053\linewidth,-4pt);
        \draw[draw=omniborder,line width=.55pt,fill=white,rounded corners=1pt]
            (-.048\linewidth,6pt) rectangle (.048\linewidth,-6pt);
        \node[font=\bfseries] at (0,0) {#1\,g};
    }},
    pics/timer beep/.style={code={
        \draw[x=1pt,y=1pt,draw=omniborder,line width=.65pt,line join=round]
            (-21,0)--(-14,0)--(-12,1)--(-10,-2)--(-8,3)--(-6,-4)--(-4,4)
            --(-2,-4)--(0,4)--(2,-4)--(4,3)--(6,-2)--(8,1)--(10,0)--(21,0);
    }}
}

\definecolor{qwenblue}{HTML}{0C2DFF}
\definecolor{alibabaorange}{HTML}{EC682C}
\newcommand{\qwentintpercent}{5}
\newcommand{\alibabatintpercent}{8}
\colorlet{qwenlight}{qwenblue!\qwentintpercent!white}
\colorlet{alibabalight}{alibabaorange!\alibabatintpercent!white}
\colorlet{omniinput}{qwenlight}
\colorlet{omniprompt}{qwenlight}
\colorlet{omniimagination}{qwenlight}
\colorlet{omnitarget}{alibabalight}
\colorlet{omnihistory}{white}
\colorlet{omniprocess}{white}
\colorlet{omniborder}{black}
\colorlet{omniarrow}{black}
\newcommand{\omnitablesize}{\small}
\newcommand{\omniheading}[2]{\textcolor{#1}{\textbf{#2}}}

\newcommand{\methodname}{Imagining}
\newcommand{\method}{\texorpdfstring{\textbf{\mbox{\methodname}}}{\methodname}}

\newcommand{\silence}{\textnormal{[silence]}}
\newcommand{\tagav}{\textnormal{[Audio-Visual]}}
\newcommand{\tagvideo}{\textnormal{[Video-Only]}}
\newcommand{\tagtext}{\textnormal{[Text]}}

\newcommand{\titlefirstline}{\methodname: Text-Only Training for}
\newcommand{\titlesecondline}{Streaming Omni-Modal Interaction}
\title{\titlefirstline\\\titlesecondline}
\author{
    \textbf{Haolin He}$^{1,2,*}$,
    \textbf{Zheqi Dai}$^{1,*}$,
    \textbf{Yuan Feng}$^{2}$,
    \textbf{Kexin Huang}$^{2,3}$,
    \textbf{Yudi Shi}$^{2,4}$ \\
    \textbf{Qi Chen}$^{2,4}$,
    \textbf{Dongchao Yang}$^{1,2}$,
    \textbf{Ziyue Jiang}$^{2}$,
    \textbf{Qize Yang}$^{2}$,
    \textbf{Hangrui Hu}$^{2}$ \\
    \textbf{Yunfei Chu}$^{2,\dagger}$,
    \textbf{Qiuqiang Kong}$^{1,\dagger}$ \\[4pt]
    $^{1}$The Chinese University of Hong Kong \quad $^{2}$Alibaba Token Hub \\
    $^{3}$Fudan University \quad $^{4}$Shanghai Jiao Tong University
}
\hypersetup{
    pdftitle={\titlefirstline\space\titlesecondline},
    pdfauthor={Haolin He, Zheqi Dai, Yuan Feng, Kexin Huang, Yudi Shi, Qi Chen, Dongchao Yang, Ziyue Jiang, Qize Yang, Hangrui Hu, Yunfei Chu, Qiuqiang Kong}
}

\begin{document}
\maketitle
{\renewcommand{\thefootnote}{\fnsymbol{footnote}}%
\footnotetext[1]{Equal contribution. $^{\dagger}$Corresponding authors.
Work done as an intern at Qwen Team, Alibaba Token Hub.}}

\begin{abstract}
A streaming omni interaction model (SOIM) processes audio, video\footnote{In this paper, \emph{video} is used to denote a sequence of visual frames without audio. \emph{Audio-visual input} refers to frames paired with sound from the same time interval.}, audio-visual, or text input chunk by chunk.
After each chunk, the SOIM decides whether to reply in text or remain silent.
Learning to stay silent for long intervals and respond proactively requires diverse, precisely annotated streaming data.
For example, a user may ask a question long before it can be answered. A single user query can also prompt the model to respond multiple times.
User queries vary widely in type and span a broad range of scenarios.
Video and audio-visual recordings of such interactions are hard to obtain.
To address this challenge, we introduce \method{}, a text-only method that trains omni models for streaming interaction.
During training, the model is instructed \textbf{to imagine a multimodal stream from successive chunks of text descriptions}.
Each chunk is paired with a target reply or a silence marker.
At inference, this instruction is removed, and real video and audio are processed by the original encoders.
We convert turn-based Qwen3-Omni into a SOIM by fine-tuning its language component with \method{} on 36,000 text-only dialogues.
Our model outperforms four open-source SOIMs on five of six benchmarks.
Our code is available at \url{https://github.com/HarlandZZC/Imagining}.

\end{abstract}

\begin{figure}[!htb]
    \centering
    \begin{minipage}{\dimexpr\textwidth-2\reportabstractinset\relax}
        \centering
        \makebox[\linewidth][c]{\includegraphics[page=1,pagebox=cropbox,width=1.0203\linewidth]{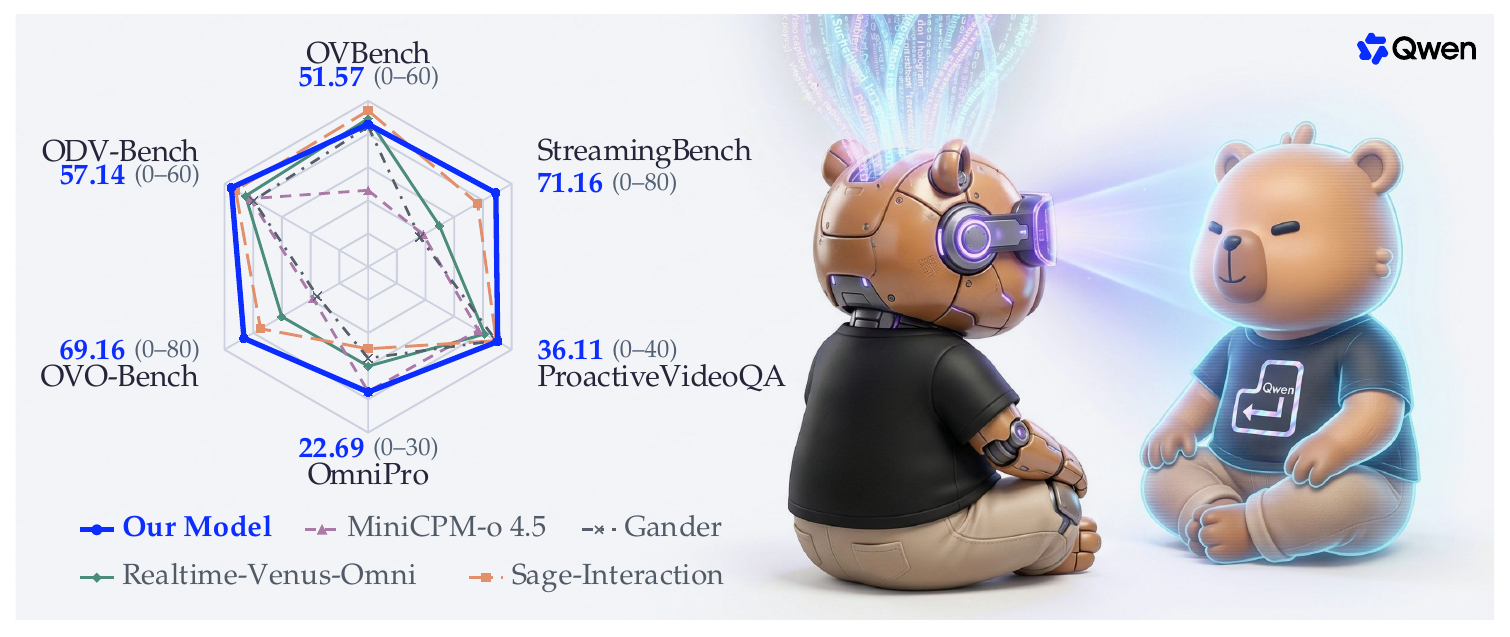}}\par
        \caption{\method{} turns Qwen3-Omni from a turn-based model into a streaming interaction model by fine-tuning its language component on 36,000 text-only dialogues. At inference, the model processes real video or audio-visual streams. It outperforms all four open-source baselines on five of the six benchmarks.}
        \label{fig:overview}
    \end{minipage}
\end{figure}

\section{Introduction}
\label{sec:introduction}

A \textbf{turn-based model} replies immediately to each user turn, regardless of content~\citep{pan2026proactive}.
A \textbf{streaming model} decides whether to reply or wait as each chunk of input arrives~\citep{cui2026minicpmo45}.
An \textbf{omni model} can process text, images, audio, and video.
Examples include Ola~\citep{liu2025ola}, Qwen2.5-Omni~\citep{xu2025qwen25omni}, Qwen3-Omni~\citep{xu2025qwen3omni}, Qwen3.5-Omni~\citep{qwen2026qwen35omni}, and Qwen3.8-Omni-Flash~\citep{qwen2026qwen38omni}.
A \textbf{streaming omni interaction model} (SOIM) decides when and how to respond to a live stream of such inputs.
For example, at a user's request, it watches a kitchen scale and reports the weight in text as soon as the timer beeps.
In streaming omni interaction, a user may ask a question long before it can be answered. A single query can also trigger multiple replies. The diversity of queries and settings creates many corner cases. For instance, a request for the weight at \emph{every} beep requires a new reply even if the reading stays the same.

Audio-only streaming data are relatively easy to synthesize. Text-to-speech and text-to-audio systems supply speech and sound effects, respectively~\citep{chen2025f5tts,liu2023audioldm}. These can be mixed with recordings to create full-duplex dialogues with pauses, interruptions, and overlapping speech.
However, video and audio-visual data are harder to obtain. Finding rare events on public video platforms requires reviewing large amounts of footage. Even after suitable clips are identified, annotators must assign a precise timestamp to each request and reply. Synthesizing long videos is also costly, and limits on clip duration can cause a video to end before the event that triggers a reply. Even short clips may contain visual artifacts or omit requested actions~\citep{huang2024vbench,yang2025longlive}.

Before trying to address these data challenges, we ask a more basic question. Can a model that already sees and hears learn \emph{when and how to reply} from text alone?
We hypothesize that this skill depends weakly on multimodal perception and mainly on how the model makes decisions based on what it perceives. The model can learn to make these decisions from text and transfer this skill to live video and audio.

Based on this hypothesis, we design \method{}, a text-only training method.
\textbf{(1)} First, a task is specified to target a particular skill, such as reporting the weight at each beep.
\textbf{(2)} A large language model (LLM) writes a script describing what the model sees and hears each second of the stream.
\textbf{(3)} In the same call, the LLM places the request and replies on this timeline. Each second without a reply is labeled as silence.
\textbf{(4)} The language component of turn-based Qwen3-Omni is fine-tuned using a system prompt \textbf{with an instruction to imagine the stream from these descriptions}.
\textbf{(5)} At inference, that instruction is removed, and real video and audio are processed by the original encoders.

With \method{}, turn-based Qwen3-Omni is converted into a SOIM for real-time interaction.
Figure~\ref{fig:overview} compares the resulting model (Our~model) with four open-source SOIMs.
Our~model leads on five of six benchmarks, scoring 36.11 on ProactiveVideoQA~\citep{wang2025proactivevideoqa}, 22.69 on OmniPro~\citep{zhao2026omnipro}, 71.16 on StreamingBench~\citep{lin2024streamingbench}, 57.14 on ODV-Bench~\citep{zeng2025streamforest}, and 69.16 on OVO-Bench~\citep{li2025ovobench}.
Sage-Interaction ranks first on OVBench~\citep{huang2025online}.

Section~\ref{sec:related-work} reviews prior work and describes streaming dialogue. Sections~\ref{sec:formulation} and~\ref{sec:pipeline} explain the method and data synthesis. Section~\ref{sec:experiments} reports the experiments, and Section~\ref{sec:outlook} discusses directions for future work.

\section{Related Work}
\label{sec:related-work}

\subsection{Streaming Omni Interaction Models}
\label{sec:observations}

Streaming omni interaction can be viewed as a multi-turn dialogue in which each turn contains a fixed-length segment of video and any accompanying audio. In this view, a SOIM is a turn-based omni model that excels at deciding, after each segment, whether to reply or wait. Its decision depends on the user's request and the evidence available so far.

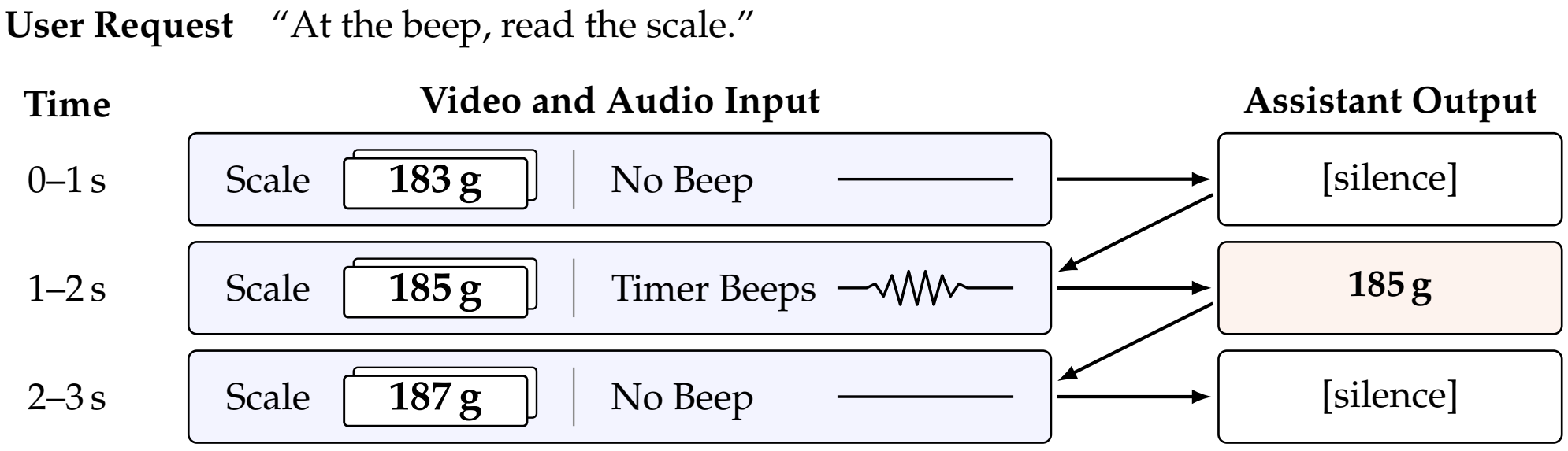
\begin{figure}[!htbp]
    \centering
    \begin{tikzpicture}[
        x=1pt,y=1pt,font=\small,
        every node/.style={inner sep=0pt,outer sep=0pt},
        block/.style={draw=omniborder,line width=.5pt,rounded corners=2pt,
            minimum height=22pt,align=center},
        observation/.style={block,fill=omniinput,minimum width=206pt},
        reply/.style={block,fill=white,minimum width=82pt}
    ]
        \node[anchor=west] at (0,0) {\textbf{User Request}\quad ``At the beep, read the scale.''};
        \node[font=\small\bfseries] at (15,-18) {Time};
        \node[font=\small\bfseries] at (147,-18) {Video and Audio Input};
        \node[font=\small\bfseries] at (331,-18) {Assistant Output};
        \foreach \row/\time/\reading/\sound/\answer/\shade in {
            1/0--1/183/No Beep/\silence{}/white,
            2/1--2/185/Timer Beeps/\textbf{185\,g}/omnitarget,
            3/2--3/187/No Beep/\silence{}/white}{
            \begin{scope}[shift={(0,{-10-26*\row})}]
                \node at (15,0) {\time\,s};
                \node[observation] (input\row) at (147,0) {};
                \node[anchor=base west] at (53,-3) {Scale};
                \pic at (103,-1) {scale display=\reading};
                \draw[omniborder!45,line width=.45pt] (136,-7) -- (136,7);
                \node[anchor=base west] at (145,-3) {\sound};
                \ifnum\row=2
                    \pic at (220,0) {timer beep};
                \else
                    \draw[omniborder,line width=.65pt] (199,0) -- (241,0);
                \fi
                \node[reply,fill=\shade] (output\row) at (331,0) {\answer};
            \end{scope}
            \draw[turn flow] (input\row.east) -- (output\row.west);
        }
        \foreach \first/\next in {1/2,2/3}{
            \draw[turn flow] ([yshift=-3pt]output\first.west) -- ([yshift=3pt]input\next.east);
        }
    \end{tikzpicture}
    \caption{\textbf{Streaming Interaction over Three Seconds.} The assistant waits for the beep, reports the weight once, and stays silent as the reading changes again. Arrows trace successive inputs and outputs.}
    \label{fig:chatml-turns}
\end{figure}

In this work, each turn spans one second. The dialogue follows Qwen3-Omni's Chat Markup Language (ChatML). A system message sets the rules for responding. Each user message contains one chunk and any text the user sends during that second. The next assistant message contains a reply or the marker \silence{}, which produces no visible reply.
In Figure~\ref{fig:chatml-turns}, the user asks once for the scale reading at the beep. The assistant waits through the first second, reports ``185\,g'' in the second, and stays silent in the third. The request stays in the dialogue history throughout all three of these turns.

StreamOV~\citep{xie2026streamov} retains recent observations and selected earlier evidence within a fixed memory budget and predicts when to reply from its hidden states.
MiniCPM-o 4.5~\citep{cui2026minicpmo45} places incoming observations and generated replies on a shared timeline.
Realtime-Venus~\citep{ant2026realtimevenus}, Sage-Interaction~\citep{sage_interaction}, and Gander~\citep{orantqing2026multimodalduplexinteractionagent} can delegate tasks and continue responding to the user.

\subsection{Streaming Multimodal Interaction Benchmarks}

OVBench~\citep{huang2025online} and ODV-Bench~\citep{zeng2025streamforest} test online perception and prediction in general videos and driving scenes, respectively.
OVO-Bench~\citep{li2025ovobench} asks models to recall past events, interpret the current scene, or wait for enough evidence to answer. StreamingBench~\citep{lin2024streamingbench} includes both visual and audio-visual questions.
ProactiveVideoQA~\citep{wang2025proactivevideoqa} rewards timely, informative answers, and OmniPro~\citep{zhao2026omnipro} matches replies to timed reference events.
Beyond the six benchmarks in this evaluation, OmniMMI~\citep{wang2025omnimmi} tests state tracking and proactive turn-taking in streaming video.
Other benchmarks embed user requests in the audio stream or evaluate personalized assistance in first-person video~\citep{lu2026omniinteract,ran2026egopro}.

\subsection{Text-Based Post-Training for Multimodal Large Language Models}

\citet{cheng2026textcentric} improve audio-visual reasoning by training an omni model on synthetic scripts of visual events, speech, and other sounds. Their full pipeline adds audio-visual training to recover perceptual accuracy.
T3~\citep{li2025t3} trains on sequences of image captions and improves accuracy on video questions about event order and attribute changes.
CORTIS~\citep{choi2026cortis} trains on written requests and produces semantic frames or function calls from speech at test time.

\section{The \method{} Method}
\label{sec:formulation}

\method{} adapts a pretrained turn-based omni model to streaming interaction through supervised fine-tuning on text alone. For each second of the stream, the model uses a written description to \emph{imagine} what it sees and hears.

\subsection{Text-Only Training}
\label{sec:text-training}

\begin{figure}[!htbp]
\centering
\begingroup
\rmfamily\fontsize{9}{10.2}\selectfont
\begin{tikzpicture}[
    x=\linewidth,y=1pt,line width=0pt,
    every node/.style={inner sep=0pt,outer sep=0pt},
    stage/.style={anchor=base west,font=\bfseries},
    role/.style={anchor=north west,font=\ttfamily\fontsize{9.5}{10.5}\selectfont},
    copy/.style={anchor=north west,align=left},
    message/.style={anchor=north east,font=\bfseries},
    operator/.style={draw=omniborder,line width=.45pt,rounded corners=2pt,
        fill=white,align=center,minimum width=.146\linewidth,minimum height=15pt},
    arrow/.style={draw=omniarrow,line width=.55pt,-{Latex[length=1.35mm,width=1mm]}},
    band/.style={draw=omniborder,line width=.5pt,rounded corners=3pt}
]
    \node[stage] at (0,11) {Text-Only Training};
    \node[stage] at (.511,11) {Audio-Visual Inference};

    \foreach \panelx/\panelend in {0/.489,.511/1}{
        \draw[band,fill=white] ([xshift=.25pt]\panelx,7) rectangle ([xshift=-.25pt]\panelend,-33);
        \draw[band,fill=omniinput] ([xshift=.25pt]\panelx,-37) rectangle ([xshift=-.25pt]\panelend,-130);
        \draw[band,fill=omnitarget] ([xshift=.25pt]\panelx,-134) rectangle ([xshift=-.25pt]\panelend,-164);
    }
    \foreach \start in {.014,.525}{
        \node[role] at (\start,3) {system};
        \node[role,text=qwenblue] at (\start,-41) {user};
        \node[role,text=alibabaorange] at (\start,-138) {assistant};
    }
    \node[copy] at (.014,-9) {Shared System Prompt\\+ Additional Training Instruction};
    \node[copy] at (.525,-9) {Shared System Prompt};
    \node[message] at (.475,-41) {Text-Only Input};
    \node[message] at (.986,-41) {Multimodal Input};
    \newcommand{\scalerequest}{At the beep, read the scale.}
    \draw[band,fill=white] (.014,-54) rectangle (.475,-123);
    \node[copy,anchor=west] at (.027,-88.5) {%
        \tagav{} A timer beeps.\\
        The scale reads 185\,g.\\[8pt]
        \tagtext{} \scalerequest};

    \pic at (.592,-62) {scale display=185};
    \node at (.593,-74) {Video Frames};
    \pic at (.593,-88) {timer beep};
    \node at (.593,-97) {Timer Beep};
    \node[anchor=west] at (.538,-117) {\scalerequest};
    \node[operator] (vision) at (.755,-65) {Vision Encoder};
    \node[operator] (audio) at (.755,-92) {Audio Encoder};
    \node at (.919,-61) {Video Features};
    \node at (.919,-71) {<|video\_pad|>};
    \node at (.919,-88) {Audio Features};
    \node at (.919,-98) {<|audio\_pad|>};
    \foreach \encoder in {vision,audio}{
        \draw[arrow] (.658,0 |- \encoder.west) -- ([xshift=-1pt]\encoder.west);
        \draw[arrow] ([xshift=1pt]\encoder.east) -- (.848,0 |- \encoder.east);
    }
    \node[copy] at (.014,-151) {Target Output \quad \textbf{185\,g}};
    \node[copy] at (.525,-151) {Example Output \quad \textbf{185\,g}};
\end{tikzpicture}
\endgroup
\caption{\textbf{One ChatML Turn during Training and Inference.} The written description replaces the video frames and audio during training. Figure~\ref{fig:system-prompts} shows the full system message for each setting.}
\label{fig:chatml-io}
\end{figure}
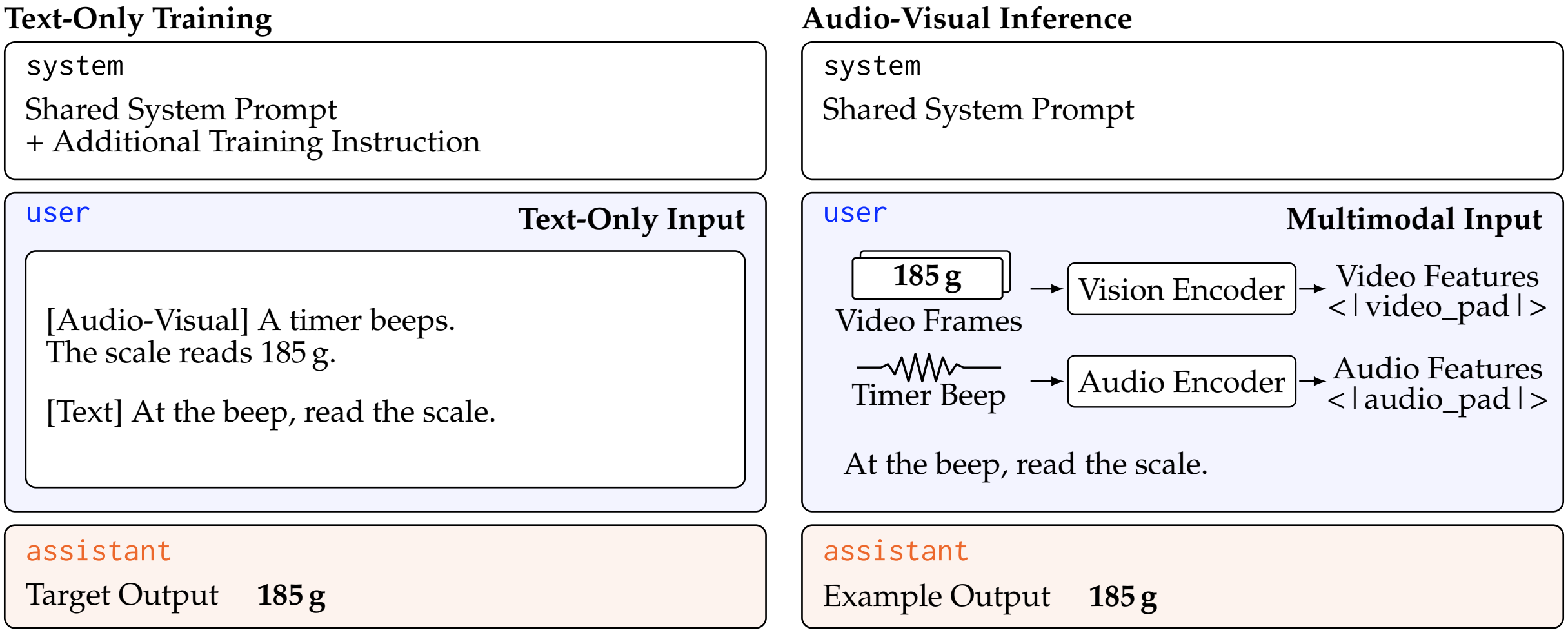

Figure~\ref{fig:chatml-io} compares training and inference for a single turn. In this example the user sends the request during the second in which the timer beeps. The training input describes both the beep and the scale reading. The tag \tagav{} identifies the description, while \tagtext{} introduces the user's words. For a stream without sound, \tagvideo{} introduces the visual description.

Figure~\ref{fig:system-prompts} gives the two parts of the system message in Figure~\ref{fig:chatml-io}. The \textbf{Shared System Prompt} tells the model to consider all available inputs and respond only when needed. The \textbf{Additional Training Instruction} explains how to interpret the tags and follow events across seconds without assuming what happens next. In this example, the beep determines \emph{when} to answer and the display determines \emph{what} to say. The target is therefore ``185\,g''. Only the language component is updated during training.

\subsection{Inference with Real Multimodal Streams}
\label{sec:transfer}

At inference, the system message retains the Shared System Prompt and omits the Additional Training Instruction. The model now receives video frames and any accompanying audio directly. The user's typed request and the format of the assistant's reply stay the same.

\begin{figure}[!htbp]
    \centering
    \begin{minipage}{\linewidth}
        \setlength{\smallskipamount}{2pt}
        \noindent
        \begin{tikzpicture}[
            x=\linewidth,line width=0pt,
            prompt/.style={anchor=north west,inner sep=6pt,outer sep=0pt,align=left,
                font=\rmfamily\fontsize{9}{10.4}\selectfont}
        ]
            \node[prompt,text width=\dimexpr.282\linewidth-12pt\relax] (shared) at (0,0) {%
                \raggedright
                \omniheading{qwenblue}{Shared System Prompt}\par\smallskip
                \input{prompts/shared_system}};
            \node[prompt,text width=\dimexpr.698\linewidth-12pt\relax] (extra) at (.302,0) {%
                \raggedright
                \omniheading{qwenblue}{Additional Training Instruction}\par\smallskip
                \input{prompts/text_imagination}};
            \coordinate (base) at (current bounding box.south);
            \begin{scope}[on background layer]
                \foreach \panel in {shared,extra}{
                    \path[fill=omniprompt,rounded corners=3pt]
                        (\panel.north west) rectangle (\panel.east |- base);
                }
            \end{scope}
        \end{tikzpicture}
    \end{minipage}
    \caption{\textbf{Shared System Prompt and Additional Training Instruction.} Training uses both panels in order. Inference uses only the left panel.}
    \label{fig:system-prompts}
\end{figure}

In the right panel of Figure~\ref{fig:chatml-io}, the frozen vision encoder processes the scale display and the frozen audio encoder processes the beep. The model receives their features at interleaved <|video\_pad|> and <|audio\_pad|> positions in the user message. After the assistant header, it generates a reply or \silence{} and continues processing the stream.

\section{Training Data Synthesis}
\label{sec:pipeline}

\begin{figure}[!htbp]
    \centering
    \begin{tikzpicture}[
        font=\rmfamily\fontsize{9}{10.8}\selectfont,
        card/.style={draw=omniborder,line width=0.6pt,rounded corners=3pt,
            inner xsep=5pt,inner ysep=4pt,align=left},
        input/.style={card,fill=omniinput,text width=80pt},
        wire/.style={draw=omniarrow,line width=0.7pt},
        flow/.style={wire,-{Latex[length=2mm,width=1.3mm]}}
    ]
        \node[input,anchor=west] (task) at (0,0) {%
            \omniheading{qwenblue}{Task Card}\\[1pt]
            Goal \textperiodcentered{} Modality\\
            When to Ask\\
            Reply Format\\
            Duration Range\\
            Reply Count Range
        };
        \node[input,below=4pt of task] (corpus) {%
            \omniheading{qwenblue}{Corpus}\\[1pt]
            English Passage
        };
        \coordinate (junction) at ($(task.east)!0.5!(corpus.east)+(8pt,0)$);
        \node[card,fill=omnitarget,text width=103pt,right=74pt of junction] (generation) {%
            \omniheading{alibabaorange}{One Text-Only Record}\\[1pt]
            Per-Second Observations\\
            Requests and Replies
        };
        \node[card,fill=white,text width=81pt,right=24pt of generation] (validation) {%
            \textbf{Format Validation}\\[1pt]
            Reply Format\\
            Number of Replies
        };

        \draw[wire,rounded corners=2pt] (task.east) -| (junction) |- (corpus.east);
        \fill (junction) circle[radius=1pt];
        \draw[flow] (junction) -- node[midway,above=2pt,align=center,font=\footnotesize,inner sep=0pt] {Large\\Language Model} (generation.west);
        \draw[flow] (generation.east) -- (validation.west);
        \draw[flow,dashed] ($(task.north east)!0.5!(task.east)$)
            -| node[pos=.25,above=2pt,font=\footnotesize,inner sep=0pt] {Selects Format Checks} (validation.north);
    \end{tikzpicture}
    \caption{\textbf{How Task Cards Guide Dialogue Generation and Format Validation.}}
    \label{fig:pipeline}
\end{figure}
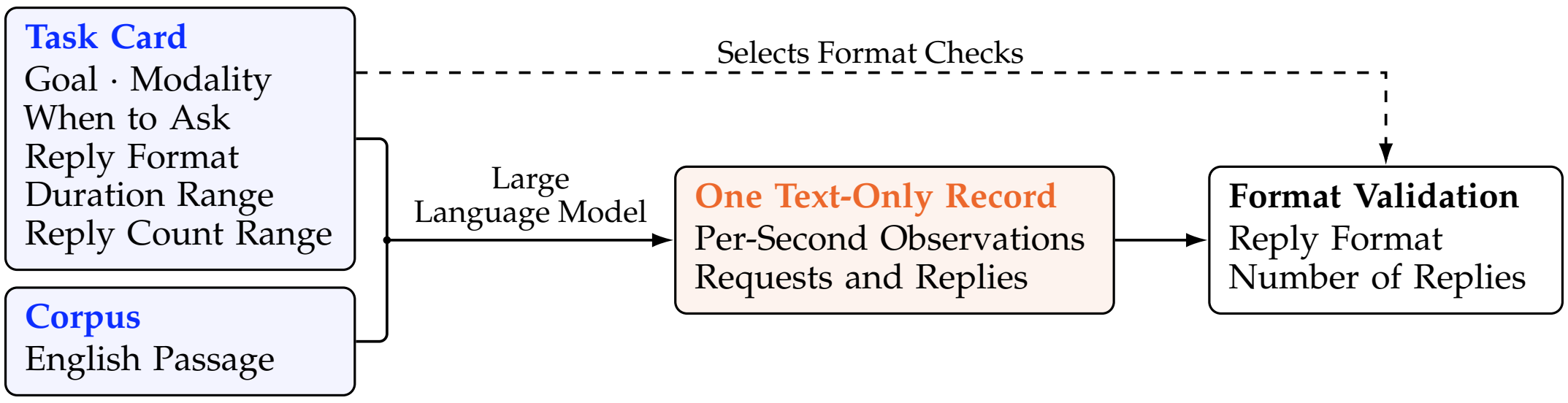

Because training requires only text, we can generate a complete dialogue in one LLM call using the two inputs in Figure~\ref{fig:pipeline}.
A \textbf{task card} specifies what the assistant should do, such as report each new event.
An \textbf{English passage} drawn at random from an independent corpus suggests a setting or activity for the scene. Sampling these passages helps keep the dialogues varied as the training set grows.

\subsection{Corpus Composition}
\label{sec:corpus}

To design our 72 task cards, we draw on the skill definitions for individual task subcategories in six benchmarks for video and audio-visual interaction~\citep{lin2024streamingbench,huang2025online,li2025ovobench,zeng2025streamforest,wang2025proactivevideoqa,zhao2026omnipro}.
These skills include counting completed actions, recalling an earlier step, and reporting a change as it happens.
To prevent data leakage, we generate the training and validation dialogues without consulting any individual benchmark examples.

Each of the 72 cards contributes 500 dialogues to the training set, for a total of 36,000.
Of these, 31,776 describe video alone and 4,224 describe synchronized audio and video.
The fixed validation set contains 1,800 additional dialogues, 25 from each card.

\subsection{Dialogue Generation and Format Validation}
\label{sec:sampling}
\label{sec:authoring}
\label{sec:compilation}
\label{sec:validation}
\label{sec:data-review}

The generator samples the dialogue duration and number of replies from the ranges defined by the task card. For each second, the LLM writes a text description of what a viewer can see or hear, along with any user request or assistant reply.

Format validation uses a fixed set of rules implemented in code. The task card determines which checks apply, as the dashed arrow in Figure~\ref{fig:pipeline} shows. The script verifies that the record covers every second in order and contains the required number of replies. For example, if the card specifies a multiple-choice question, the reply must be a single uppercase letter identifying one of the options. If the card asks for a count directly, the reply must be a non-negative integer written in digits. The script assigns \silence{} to each second without a reply.

Figure~\ref{fig:example} shows a generated eight-turn dialogue about a card payment. The user asks once for updates. Five turns have replies (in orange) and three are silent. The assistant reports approval at 5--6\,s, stays silent while the customer grips the card, and reports its removal when the card leaves the slot at 7--8\,s.

\begin{figure}[!htbp]
    \centering
    \begingroup
    \newcommand{\textreplycell}[1]{\textcolor{alibabaorange}{#1}}
    \newcommand{\replycolumnstart}{.796}
    \input{examples/card_payment}
    \begin{tikzpicture}[
        x=\linewidth,y=1pt,
        font=\rmfamily\fontsize{9}{10.2}\selectfont,
        cell/.style={anchor=north west,inner xsep=5pt,inner ysep=3.6pt,outer sep=0pt,align=left},
        heading/.style={cell,inner ysep=1.5pt,font=\small\bfseries},
        target/.style={cell,inner xsep=4pt,text width=\dimexpr\linewidth-\replycolumnstart\linewidth-8pt\relax},
        panel/.style={rounded corners=2.5pt}
    ]
        \node[heading,anchor=north] at (.036,0) {Time};
        \node[heading] at (.074,0) {User Message for This Second (Text-Only)};
        \node[heading,inner xsep=4pt] at (\replycolumnstart,0) {Assistant Target};
        \draw[omniborder!50,line width=.45pt] ([xshift=.25pt]0,-13) -- ([xshift=-.25pt]1,-13);
        \coordinate (top) at (0,-17);
        \newcommand{\paymentturn}[4]{%
            \node[cell,anchor=north] at (.036,0 |- top) {#2};
            \node[cell,text width=\dimexpr.661\linewidth-10pt\relax] at (.074,0 |- top) {%
                \raggedright\hyphenpenalty=10000\parskip=2pt
                \spaceskip=.28em plus .04em minus .035em
                \rightskip=0pt plus 3em\parfillskip=0pt plus 6em #3\par};
            \def\thistarget{#4}\def\quiettarget{\silence{}}%
            \ifx\thistarget\quiettarget
                \coordinate (leftbase) at (0,0 |- current bounding box.south);
                \node[target,anchor=west] at ($(\replycolumnstart,0 |- top)!.5!(\replycolumnstart,0 |- leftbase)$) {#4};
            \else
                \node[target] at (\replycolumnstart,0 |- top) {%
                    \raggedright\hyphenpenalty=10000
                    \spaceskip=.25em plus .05em minus .05em
                    \rightskip=0pt plus 3em\parfillskip=0pt plus 2em #4\par};
            \fi
            \coordinate (base) at (0,0 |- current bounding box.south);
            \begin{scope}[on background layer]
                \fill[panel,omniinput] (.074,0 |- top) rectangle (.735,0 |- base);
                \ifx\thistarget\quiettarget\else
                    \fill[panel,omnitarget] (\replycolumnstart,0 |- top) rectangle (1,0 |- base);
                \fi
            \end{scope}
            \coordinate (middle) at ($(top)!.5!(base)$);
            \coordinate (in#1) at (.735,0 |- middle);
            \coordinate (out#1) at (\replycolumnstart,0 |- middle);
            \draw[turn flow] (in#1) -- (out#1);
            \ifnum#1>1
                \draw[turn flow] ([yshift=-4pt]previous) -- ([yshift=4pt]in#1);
            \fi
            \coordinate (previous) at (out#1);
            \coordinate (top) at ([yshift=-4pt]base);
        }
        \cardpaymentrows
    \end{tikzpicture}
    \endgroup
    \caption{\textbf{Eight Turns of a Card Payment at a Café.} Each horizontal arrow connects the input to its training target. Each diagonal arrow leads to the next second of the same dialogue.}
    \label{fig:example}
\end{figure}

\section{Experiments}
\label{sec:experiments}

\method{} adapts turn-based Qwen3-Omni-30B-A3B-Instruct~\citep{xu2025qwen3omni} to streaming interaction by fine-tuning only its language component on the 36,000 text-only dialogues in Section~\ref{sec:pipeline}.

\textbf{Training Loss.}
For a model with parameters $\theta$, each dialogue $d$ contributes one loss $L_d(\theta)$. Averaging these losses over the set of dialogues $\mathcal{D}$ gives the training objective
\begin{equation}
    \mathcal{L}_{\mathcal{D}}(\theta)
    = \frac{1}{|\mathcal{D}|}\sum_{d\in\mathcal{D}} L_d(\theta).
    \label{eq:training-loss}
\end{equation}
Within dialogue $d$, the model predicts each assistant target token $x_{d,t}$ from the preceding tokens $x_{d,<t}$. Its loss at position $t$ is
\begin{equation}
    \ell_{d,t}(\theta) = -\log p_\theta(x_{d,t}\mid x_{d,<t}).
\end{equation}
Let $\mathcal{R}_d$ and $\mathcal{S}_d$ denote the target positions in text replies and \silence{} turns, respectively. In both cases, supervision includes the end marker and trailing newline of each turn. A text-reply token has weight $\lambda$, and a silence token has weight one. The loss for dialogue $d$ is
\begin{equation}
    L_d(\theta) =
    \frac{\displaystyle \lambda\sum_{t\in\mathcal{R}_d}\ell_{d,t}(\theta)
          + \sum_{t\in\mathcal{S}_d}\ell_{d,t}(\theta)}
         {|\mathcal{R}_d|+|\mathcal{S}_d|}.
\end{equation}
The denominator counts each supervised token once, regardless of its weight. Training and checkpoint selection use the same reply weight.

\begin{figure}[!htbp]
    \centering
    \includegraphics[width=\linewidth]{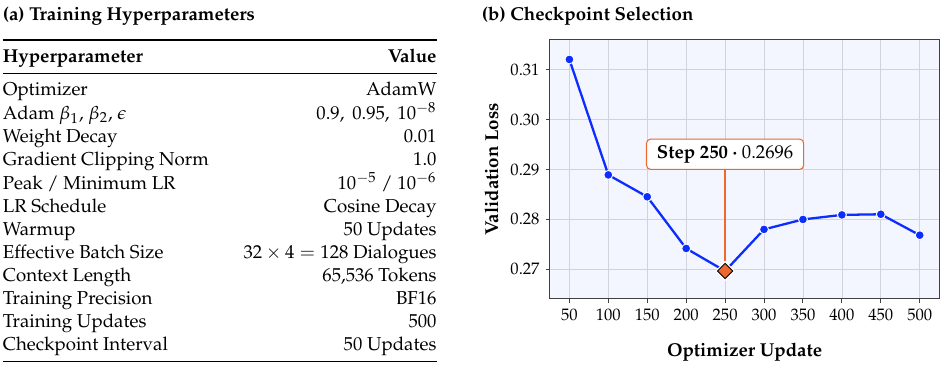}
    \caption{\textbf{Training Hyperparameters and Validation Loss by Checkpoint.}}
    \label{fig:training-setup}
\end{figure}

\textbf{Checkpoint Selection.}
The model is trained for 500 updates with an effective batch size of 128 dialogues (Figure~\ref{fig:training-setup}a).
Every 50 updates, the mean loss in Equation~\eqref{eq:training-loss} is computed on the same 1,800 text-only dialogues held out for validation.
The loss reaches its minimum of 0.2696 at step 250, marked by the orange diamond in Figure~\ref{fig:training-setup}b. This checkpoint is used for all six benchmarks.

\textbf{Evaluation.}
The comparison includes four open-source baselines that natively process streaming audio and video and decide when to reply. Each baseline runs with its optional memory features disabled. Table~\ref{tab:results} reports fresh runs of all five models on the same 23,705 questions from six benchmarks with text queries. Within each benchmark, every model receives the same text requests at the same times and the same frames at the same sampling rate. The evaluator uses YaRN~\citep{peng2023yarn} to extend a model's native context window when the input and the space reserved for its reply exceed that limit.

Each baseline uses its native streaming inference procedure. It uses its usual system prompt on five benchmarks and the task instructions on OmniPro. The evaluator extracts replies according to each model's output format and applies the same aggregation and scoring rules to all five models within each benchmark. On OmniPro, for example, it joins adjacent reply fragments at most two seconds apart before matching replies to reference events. Appendix~\ref{app:evaluation} gives the full protocol for each benchmark.

The evaluation covers six benchmarks. ProactiveVideoQA~\citep{wang2025proactivevideoqa} measures how quickly replies cover the reference answer using proactive area under the curve (PAUC) at $\omega=0.5$. OmniPro~\citep{zhao2026omnipro} uses joint F1 to credit replies that meet both timing and content requirements. StreamingBench~\citep{lin2024streamingbench} and OVBench~\citep{huang2025online} report the fraction of questions answered correctly. ODV-Bench~\citep{zeng2025streamforest} measures accuracy on answered questions within each task. OVO-Bench~\citep{li2025ovobench} measures accuracy per question for past and current events and per test point for forward tasks. Each task contributes in proportion to its original question count. All benchmark scores range from 0 to 100.

\begin{table}[!htbp]
    \centering
    \omnitablesize
    \setlength{\tabcolsep}{1.5pt}
    \renewcommand{\arraystretch}{1.13}
    \begin{tabular*}{\textwidth}{@{\extracolsep{\fill}}lcccccc@{}}
        \toprule
        \textbf{Model} & \textbf{ProactiveVideoQA} & \textbf{OmniPro} & \textbf{StreamingBench} & \textbf{OVBench} & \textbf{ODV-Bench} & \textbf{OVO-Bench} \\
        \midrule
        MiniCPM-o 4.5       & 30.70 & 22.61 & 30.82 & 27.66 & 49.27 & 30.65 \\
        Gander              & 35.66 & 16.56 & 28.71 & 50.75 & 47.87 & 28.30 \\
        Realtime-Venus-Omni & 32.50 & 18.01 & 39.71 & 53.57 & 51.22 & 48.12 \\
        Sage-Interaction    & 35.71 & 14.86 & 61.02 & \textbf{56.46} & 55.39 & 59.93 \\
        \textbf{Our Model}  & \textbf{36.11} & \textbf{22.69} & \textbf{71.16} & 51.57 & \textbf{57.14} & \textbf{69.16} \\
        \bottomrule
    \end{tabular*}
    \arrayrulecolor{black}
    \caption{\textbf{Scores on six streaming benchmarks.} Bold marks the highest score in each column. Table~\ref{tab:eval-inputs} lists the input modalities and frame rates for each benchmark.}
    \label{tab:results}
\end{table}

\textbf{Results.} Our model leads on five of the six benchmarks in Table~\ref{tab:results}. On ProactiveVideoQA, our model scores 36.11 versus 35.71 for Sage-Interaction. On OmniPro, the gap between our model (22.69) and MiniCPM-o~4.5 (22.61) is only 0.08 points in joint F1.

StreamingBench includes video-only and audio-visual questions. Our~model scores 71.16, 10.14 points above Sage-Interaction (61.02). On ODV-Bench, which tests perception and risk prediction in driving scenes, our model scores 57.14 compared with 55.39 for Sage-Interaction. OVO-Bench tests recall of past events, understanding of the current scene, and when to reply as evidence accumulates. Our model scores 69.16 on OVO-Bench, a lead of 9.23 points over Sage-Interaction, which has the highest baseline score at 59.93.
On OVBench, which tests perception, recall, and prediction from up to 32 seconds of video, Sage-Interaction leads with 56.46, followed by Realtime-Venus-Omni with 53.57. Our model ranks third with 51.57, 4.89 points behind the leader.

\FloatBarrier

\section{Conclusion and Future Work}
\label{sec:outlook}

We propose \method{}, a text-only training method for streaming omni interaction models. The model learns when to reply by imagining a stream from successive one-second descriptions. With \method{}, we transform turn-based Qwen3-Omni into a streaming omni interaction model by fine-tuning its language component on 36,000 text-only dialogues. At inference, the Additional Training Instruction is removed, and real video and audio are processed by the frozen encoders. Our~model outperforms all four open-source baselines on five of six benchmarks covering 23,705 questions (Table~\ref{tab:results}). It scores 71.16 on StreamingBench and 69.16 on OVO-Bench, exceeding the strongest baseline by 10.14 and 9.23 points, respectively. On the two benchmarks that let the model choose when to speak throughout a session, it scores 36.11 on ProactiveVideoQA and 22.69 on OmniPro.

We see potential applications for \method{} beyond the streaming dialogue tasks evaluated here. A full-duplex audio-visual front-end model can rehearse delegating tasks to a back-end model and exchanging information with it. A full-duplex embodied agent can imagine audio, video, or other sensory inputs and produce an action plan. In human--computer dialogue, a model can imagine audio-visual inputs and practice emotionally appropriate replies across a wider range of corner cases. For audio-visual agentic tasks with few demonstrations, \method{} may broaden the range of solutions an agent explores. More generally, textual imagination may help models ground text-based reasoning in audio and video when real training data are scarce.

\bibliographystyle{unsrtnat}
\bibliography{references}
\appendix
\section{Evaluation Protocol}
\label{app:evaluation}

Table~\ref{tab:eval-inputs} lists the number of questions, frame rate, and input modalities for each benchmark.
Within each benchmark, all five models receive the same questions, answer options in the same order, and frames sampled at the same times.
All six evaluations of our model use the checkpoint selected in Section~\ref{sec:experiments}.
All models generate text with speech synthesis disabled.

\begin{table}[!htbp]
    \centering
    \omnitablesize
    \setlength{\tabcolsep}{8pt}
    \begin{tabular}{@{}lrrl@{}}
        \toprule
        Benchmark & Questions & FPS & Input Modality \\
        \midrule
        ProactiveVideoQA & 1,427 & 1 or 2 & Video \\
        OmniPro          & 2,700 & 1 & Audio-Visual \\
        StreamingBench   & 4,500 & 1 & Video and Audio-Visual \\
        OVBench          & 7,090 & 2 & Video \\
        ODV-Bench        & 6,348 & ${\sim}1$ & Video \\
        OVO-Bench        & 1,640 & 1 & Video \\
        \bottomrule
    \end{tabular}
    \caption{\textbf{Inputs for Each Benchmark.}
    Frame rates count source frames per second (FPS).
    Repeating a frame inside an encoder adds no new observation.}
    \label{tab:eval-inputs}
\end{table}

\subsection{Observations and Scores}

On ProactiveVideoQA and OmniPro, the model receives a request once and decides every second whether to reply. Its earlier replies and decisions to wait remain in the same session.
On the other four benchmarks, the evaluator starts a fresh session for each query and supplies the stream up to the query time. For each earlier chunk, the evaluator inserts the model's silence marker or listen action. The model first decides whether to answer when it receives the query.

Each model retains the full history of the current query. The four baselines have a native context limit of 40,960 positions each. Our model has a limit of 65,536 positions.
If the input and the space reserved for a reply exceed this limit, the evaluator extends the context window with YaRN~\citep{peng2023yarn}. It chooses the smallest integer scale factor that accommodates both the input and the reply budget.

Each benchmark score in Table~\ref{tab:results} is a weighted mean of task scores.
Let $N_c$ be the number of questions in task $c$ and $s_c$ its score on a scale from zero to one.
The benchmark score is $100\sum_c N_c s_c / \sum_c N_c$.
A question with several reference windows or test points contributes all of them to $s_c$ but counts only once toward $N_c$. For example, the 82 repetition counting questions on OVO-Bench contribute 698 test points. The scorer uses 698 to compute accuracy and 82 to weight the task.

\subsection{System Prompts and Replies}

Each model keeps its own dialogue format.
Realtime-Venus-Omni and MiniCPM-o 4.5 use the system prompt ``Streaming Omni Conversation.''
Both choose whether to listen or speak.
The evaluator reads the generated tokens in order and preserves the first token of each reply.
On OVO-Bench, a completed MiniCPM-o 4.5 reply still counts if the model resumes listening in the same turn.

Sage-Interaction uses its English front-end prompt.
It can listen while evidence is incomplete, speak when it can answer, or delegate a request.
Gander uses its Chinese duplex prompt with an empty tool list.
It can listen, speak, interrupt, or request a tool.
The prompt asks it to identify the speaker and ignore unrelated sounds.
The evaluator scores only the text addressed to the user.
It removes private reasoning, tool calls, and delegation requests before scoring each reply.

Our model uses the Shared System Prompt in Figure~\ref{fig:system-prompts} on all six benchmarks.
It receives the task in a user message and emits \silence{} when no reply is needed.
On OmniPro, the four baselines replace their usual system prompt with the task instructions.
For counting tasks, the evaluator uses the same parser to extract numerical answers from all five models' replies.

\subsection{ProactiveVideoQA}

ProactiveVideoQA~\citep{wang2025proactivevideoqa} tests how soon a model can answer an open-ended question as the video unfolds.
The model sees the question once at the start and makes one decision at the end of each video second.
The evaluator samples two frames per second for web videos (WEB) and one for first-person videos (EGO), television clips (TV), and video anomaly detection (VAD).
TV subtitles appear only when the stream reaches their timestamps.

Proactive area under the curve (PAUC) rewards answers that cover the reference content early. Each reference window is a time interval in which the model can earn credit for an answer. The evaluator collects replies in chronological order within that window and removes duplicate sentences.
After each new reply, an LLM judge grades the accumulated answer against the question and reference.
Grades 1, 2, and 3 map to scores 0, 1, and 2 for incorrect, partial, and nearly complete answers.

At the start of a window, the score is 0.5. Each graded reply replaces the previous score with the new grade mapped to the 0--2 scale. For a reply received $t$ seconds after the window opens, this change takes effect at $(1-\omega)t$ seconds. At $\omega=0$, the evaluator uses the actual reply time. At $\omega=1$, all changes take effect at the start of the window. The evaluator computes PAUC at $\omega=0$, $0.5$, and $1$. Table~\ref{tab:results} reports the middle setting, which rewards both timely and correct replies.

PAUC is the area under this score curve divided by twice the window length. For example, if the model never replies, the score stays at 0.5 throughout the window, giving a PAUC of $0.5/2=0.25$.

Within each subset, all reference windows have equal weight.
WEB, EGO, TV, and VAD have 1,328, 1,575, 500, and 107 windows, respectively.
Their weights in Table~\ref{tab:results} follow the corresponding counts of 500, 326, 500, and 101 original questions.
This gives each subset a weight independent of how many replies its questions require.

\subsection{OmniPro}

OmniPro~\citep{zhao2026omnipro} scores the timing and content of each reply in its online evaluation setting.
The evaluator rounds the question time and the end of the video to the nearest second and includes both endpoints.
Each second provides one frame and any available audio.
The evaluator joins adjacent reply fragments at most two seconds apart. It assigns the merged reply the time of the first fragment.

Each reply can match one reference event.
The evaluator considers a reply and an event as a candidate pair if their timestamps differ by at most three seconds. It sorts the candidates by absolute time difference.
It selects the closest pair and removes both members before considering the next pair.
If the reply fails the content check, the pair earns no credit and neither member can be matched again.

Instant event alerts and semantic condition alerts require only a time match.
Target grounding requires the correct cell in a three-by-three grid.
State monitoring requires the new state name, ignoring case and surrounding spaces.
Snapshot, cumulative, and distinct-object counts must match the reference integer.
The parser accepts digits and English or Chinese number words that specify one unambiguous nonnegative integer.
For event narration and step instructions, gemini-3-flash-preview compares the reply with the reference in the context of the request.
The reply passes if it receives a rating of at least three on a five-point scale.

For each task, the evaluator pools events across its 300 questions. Let $E$ be the number of model replies, $G$ the number of reference events, and $C$ the number of pairs that meet the task's timing and content requirements.
Joint F1 is $2C/(E+G)$, or zero if both counts are zero.
The scorer rounds each task score to four decimal places before taking the mean over the nine tasks.

\subsection{Multiple-Choice Replies}

Table~\ref{tab:question-types} groups the questions on the four remaining benchmarks.
The evaluator presents each multiple-choice question once at time $T$.
The first opportunity to reply is at $T$, even if the video ends earlier.
At $T+1$ and $T+2$ seconds, the evaluator supplies a new observation and allows another reply without repeating the question.
StreamingBench, OVBench, and ODV-Bench take the first nonempty reply, even if it is wrong or cannot be parsed.
OVO-Bench gives one point if any of these replies is correct.
For example, consider a question with B as the correct option.
If the model selects A and then B one second later, only OVO-Bench awards credit for the second reply.

\begin{table}[!htbp]
    \centering
    \omnitablesize
    \setlength{\tabcolsep}{4pt}
    \begin{tabularx}{\textwidth}{@{}llr>{\raggedright\arraybackslash}X@{}}
        \toprule
        Benchmark & Question Group & Questions & Skills or Events Tested \\
        \midrule
        StreamingBench & Visual & 2,500 & Object, Attribute, Action, and Text Recognition, Counting, Spatial and Event Understanding, Causal Reasoning, Prediction, and Summarization \\
        & Audio-Visual & 1,500 & Emotion, Setting, Sound Source, Audio-Visual Alignment, and Anomalous or Misleading Context \\
        & Sequential & 250 & Questions That Depend on Earlier Questions and Answers \\
        & Proactive Output & 250 & Producing a Specified Phrase When an Event Occurs \\
        \midrule
        OVBench & Temporal Perception & 1,467 & Step Timing, Object Presence over Time, and Action Order \\
        & Temporal Verification & 1,631 & Verifying a Step, an Object's Presence, or a Continuing Action \\
        & Memory & 1,714 & Recalling Procedures, Trajectories, and Actions \\
        & Prediction & 1,083 & Predicting Goals or Steps, Movement, and Actions \\
        & Spatial Perception & 643 & Locating Objects and Actions \\
        & Motion & 552 & Tracking Object and Action Trajectories \\
        \midrule
        ODV-Bench & Static Objects & 1,639 & Traffic Perception, Recall, Driving Decisions, Hallucination Detection, Change Detection, and Information Extraction \\
        & Moving Objects & 2,999 & Predicting Actions, Positions, and Distances \\
        & Interactions & 1,710 & Predicting and Analyzing Risks and Explaining Accidents \\
        \midrule
        OVO-Bench & Past Events & 631 & Recalling Events, Ordering Actions, and Detecting Hallucinations \\
        & Current Evidence & 837 & Reading Text, Recognizing Objects, Actions, and Attributes, Spatial Reasoning, and Prediction \\
        & Forward Tasks & 172 & Counting Repetitions, Identifying Steps, and Judging Whether Enough Information Is Available to Answer a Question \\
        \bottomrule
    \end{tabularx}
    \caption{\textbf{Question Types on the Four Benchmarks with Scheduled Queries.}
    Each question appears once, even when the evaluator checks the model's response at several times.}
    \label{tab:question-types}
\end{table}

The parser accepts an uppercase option token followed by an end marker.
Otherwise it skips leading spaces and checks only the first character of the visible reply.
The letter must identify an option in the current question.
An invalid reply counts as an incorrect answer.
If the model stays silent at all three times, ODV-Bench excludes the question from the task's accuracy denominator. The other three benchmarks count the question as incorrect.

\subsection{StreamingBench}

For StreamingBench~\citep{lin2024streamingbench}, sampling starts 0.9 seconds into each clip and continues at one frame per second.
The 4,250 multiple-choice questions include 2,500 visual questions, 1,500 audio-visual questions, and 250 sequential questions with audio.
Sequential questions include the earlier questions and reference answers from the same video.

The 250 proactive output questions use video without audio.
At each second after the request, the evaluator starts a new session and replays the video from the request to that point.
It asks whether the model should output the target phrase.
If the lowercased reply contains yes, the evaluator stops polling. It then starts a new session with the same video prefix and asks the model to fulfill the original request. If no poll triggers this step, the evaluator scores the reply to the last poll.
The final reply must contain the target phrase with matching case and occur within two seconds of the reference time.
The final score gives all 4,500 questions equal weight.

\subsection{OVBench}

OVBench~\citep{huang2025online} uses the most recent 32 seconds of video at the question time.
Starting with the last frame visible at the query time, the evaluator samples backward at two frames per second and selects at most 64 frames.
The model receives the frames in time order with their indices and timestamps.
The instruction to inspect events, objects, and actions precedes the question in the user message.
Each of the 16 subtasks includes every question in its accuracy calculation.
Weighting by question count gives accuracy over all 7,090 questions in the benchmark.

\subsection{ODV-Bench}

ODV-Bench~\citep{zeng2025streamforest} samples the driving interval specified for each question.
The reader leaves a margin of 0.1 seconds at the end of the source file.
It selects roughly one frame per second, with a minimum of four when available and a maximum of 2,048.
It splits the interval into equal parts and takes the middle frame of each part.
Distance prediction, risk prediction, and traffic change detection use two options.
The other nine tasks each offer four choices.

For each task, accuracy is the number of correct replies divided by the number of nonempty replies. If the model never answers, the task scores zero. Its weight in the benchmark still depends on the original question count. For example, MiniCPM-o 4.5 answers none of the 156 questions about accident causes. This task scores zero and retains its weight of $156/6{,}348$ in the overall score.

\subsection{OVO-Bench}

OVO-Bench~\citep{li2025ovobench} includes 1,468 multiple-choice questions. Three tasks concern past events and six concern the current scene.
Each question uses the video from its start up to the query time.
The evaluator records the first correct choice across the three response times.
Each question earns at most one point.

In the three forward tasks, the evaluator checks the same question at several points as the video unfolds. The 172 questions yield 1,567 test points.
At each point, the evaluator presents the video from the beginning up to that time and requests a single reply.
Each query excludes replies from earlier test points.
Silence earns no credit at that test point.

Repetition counting (REC) asks for the total number of completed actions across all people in the video.
At each of the 698 points from 82 questions, the scorer joins the digit strings in the reply and compares the result with the reference count.

Sequential step recognition (SSR) covers 629 points from 42 questions.
The model decides whether a specified step is in progress at the time of the query.
Clues Reveal Responding (CRR) covers 240 points from 48 questions.
The model judges whether the video already contains enough information to answer the question.
For both tasks, the scorer accepts a reply containing the expected Yes or No with matching case.
It also accepts Y or N if the reply consists of that letter alone.

The score for each forward task is the fraction of test points answered correctly.
For example, the scorer divides the number of correct REC replies by 698.
The weight of REC is $82/1{,}640$, since the benchmark counts each original question once.

\end{document}